\documentclass[letterpaper, 10 pt, conference]{ieeeconf}  %

\IEEEoverridecommandlockouts                              %

\usepackage{myconfig}
\usepackage{array}
\usepackage{placeins}

\DeclareMathOperator*{\argmin}{arg\,min}
\newcommand{\matthree}{MAT$^{3}$}

\makeatletter
\renewcommand{\paragraph}{\@startsection{paragraph}{4}{\z@}%
  {1.0ex plus 0.3ex minus 0.2ex}%
  {0ex}%
  {\normalfont\normalsize\bfseries}}
\makeatother

\makeatletter
\long\def\@makecaption#1#2{%
\ifx\@captype\@IEEEtablestring%
\begin{center}{\footnotesize #1}\\{\footnotesize #2}\end{center}%
\@IEEEtablecaptionsepspace%
\else
\@IEEEfigurecaptionsepspace%
\setbox\@tempboxa\hbox{\footnotesize #1.~~ #2}%
\ifdim \wd\@tempboxa >\hsize%
\setbox\@tempboxa\hbox{\footnotesize #1.~~ }%
\parbox[t]{\hsize}{\footnotesize \noindent\unhbox\@tempboxa#2}%
\else%
\ifcenterfigcaptions \hbox to\hsize{\footnotesize\hfil\box\@tempboxa\hfil}%
\else \hbox to\hsize{\footnotesize\box\@tempboxa\hfil}%
\fi\fi\fi}
\makeatother

\usepackage{tikz}
\usetikzlibrary{shapes.geometric}
\newcommand{\peground}{\tikz[baseline=-0.5ex]{\draw[line width=0.45pt] (0,0) circle (0.72ex);}}
\newcommand{\pegsquare}{\tikz[baseline=-0.5ex]{\node[draw,line width=0.45pt,regular polygon,regular polygon sides=4,inner sep=0pt,minimum size=1.35ex]{};}}
\newcommand{\pegtriangle}{\tikz[baseline=-0.5ex]{\node[draw,line width=0.45pt,regular polygon,regular polygon sides=3,inner sep=0pt,minimum size=1.6ex]{};}}
\newcommand{\pegpentagon}{\tikz[baseline=-0.5ex]{\node[draw,line width=0.45pt,regular polygon,regular polygon sides=5,inner sep=0pt,minimum size=1.55ex]{};}}
\newcommand{\pegstar}{\tikz[baseline=-0.5ex]{\node[draw,line width=0.45pt,star,star points=5,star point ratio=2.2,inner sep=0pt,minimum size=1.9ex]{};}}
\newcommand{\lora}{$\pi_{0.5}$-LoRA}

\newcommand{\tameso}{\textsc{TaMeSo}}
\newcommand{\dmin}{\ensuremath{\mathcal D^{-}}}
\newcommand{\dplus}{\ensuremath{\mathcal D^{+}}}
\newcommand{\dsetminus}{{\setlength{\fboxsep}{1pt}\colorbox{hcsBg}{\dmin{}}}}

\newcommand{\methodminus}{\method{}-\dmin{}}
\newcommand{\methodplus}{\method{}-\dplus{}}
\newcommand{\loraplus}{\lora{}-\dplus{}}
\newcommand{\loraminus}{\lora{}-\dmin{}}

\newcommand{\Q}[1]{\ensuremath{\bm{\mathcal{Q}}\bm{#1}}}

\title{\LARGE \bf Act with Sight, Verify by Touch:\\Adapting VLAs to Object Insertion via \tmfull{} Retrieval}

\author{Takuma Tsukakoshi$^{1\ast\dagger}$, Yang-Sen Lin$^{2\ast\dagger}$, Toshihiko Fukushima$^{3}$, Masashi Hamaya$^{3\ddagger}$, and Mai Nishimura$^{3\ddagger}$%
\thanks{$^{1}$Waseda University. $^{2}$National Yang Ming Chiao Tung University.}%
\thanks{$^{3}$OMRON SINIC X Corporation. $^{\ast}$Equal contribution.}%
\thanks{$^{\dagger}$Work done during an internship at OMRON SINIC X Corporation.}%
\thanks{$^{\ddagger}$Joint last authors. \{masashi.hamaya, mai.nishimura\}@sinicx.com}%
\thanks{This work was supported by JST PRESTO (JPMJPR24T9, JPMJPR2518).}%
}

\begin{document}

\maketitle
\thispagestyle{empty}
\pagestyle{empty}

\begin{abstract}
Vision-language-action (VLA) models remain brittle on contact-rich
manipulation. Object insertion requires force and tactile feedback, which
is absent from the image-action corpora that pretrain VLA models. We ask
how to supply force and tactile modality to a pretrained VLA from tens of
demonstrations. Fine-tuning the VLA alone is not sufficient: vision and
language priors come from web-scale corpora, while each tactile sample
requires a physical contact event on real hardware, so tens of
demonstrations fall orders of magnitude short of what would shift the
pretrained action distribution. The corrective motions within insertion
settle in the tail of that distribution. 
To address this, we propose \method~(\methodfull), a test-time verifier that supplies force and tactile feedback
from outside the policy. \method~stores tactile primitives from past
demonstrations as force-tactile embeddings in a non-parametric memory,
and re-ranks the candidate actions a policy generates by nearest-neighbor
distance to the stored primitives under the current contact state. The
policy never reads touch.
On
real-robot peg-in-hole insertion, we compare the fine-tuned VLA with
and without the verifier. \method~raises success from 65.6\% to 84.4\% on a
demonstrated peg shape and from 18.8\% to 75.0\% on a shape absent from the
memory. We believe that \method~, a test-time verifier is a promising route to equipping pretrained policies with
modalities their pretraining never supplied.
\end{abstract}

\section{INTRODUCTION}

Vision-language-action (VLA) models manipulate objects given an image and a language instruction,
and they are expected to generalize across diverse scenes and objects~\cite{black2024pi0,black2025pi05,molmoact2025,kim2024openvla}. 
Extending such capability to contact-rich domains would benefit industrial applications such as
peg-in-hole insertion, connector mating, shaft insertion, and press-fit assembly.
Object insertion requires adaptive motions driven by force and tactile feedback, and vision-based demonstrations do not capture those subtle changes. The straightforward direction is to collect the missing modality together with such fine-grained motions and \diff{integrate them into policy learning}~\cite{yang2024unitouch,higuera2024sparsh,huang2025tactilevla,zhang2025vtla,cheng2025omnivtla,zhang2026tacvla}.
\emph{How can we equip a pretrained VLA with force and tactile sensing for peg-in-hole insertion, given only tens of demonstrations?}

Three intertwined problems make this adaptation difficult. The first is the modality. A pretrained VLA reads vision and language, and its input carries no force or tactile channel. Prior work reports that naively fusing a new modality into the policy input can disturb the pretrained behavior~\cite{yu2025forcevla,vandermerwe2026tapvla}. The second is scale. Tens of contact demonstrations are small beside a vision-language pretraining corpus. \diff{The fine adjustments they carry may remain difficult for the policy to select reliably.} The third is the motion. Pretraining taught coarse, large-scale motions such as pick-and-place, while insertion asks for millimeter-scale corrections. A misalignment far below the peg width already jams the peg. \diff{These challenges motivate using contact experience at test time as well as during policy adaptation.}

\begin{figure}[!t]
\centering
\includegraphics[width=\columnwidth]{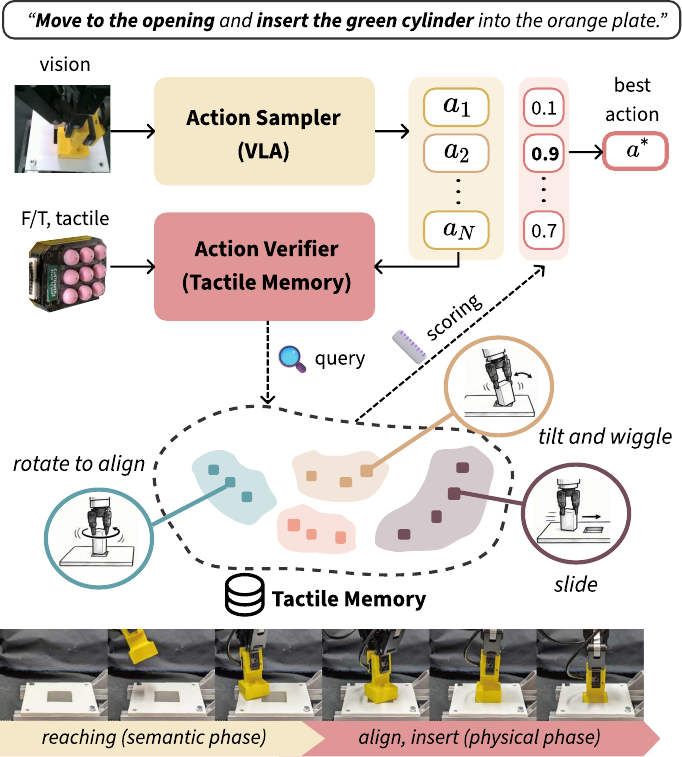}
\caption{%
\textbf{\method}~(\methodfull): The VLA generates action
candidates from a vision observation and a language instruction. The verifier
queries the tactile memory with the current touch and those
candidates, scores each one, and reranks them. The resulting score decides
which action the robot executes.}
\label{fig:teaser}
\end{figure}

To address these difficulties, we propose \methodfullbf{} (\method{}), which holds the tactile modality and its corresponding actions \textbf{outside} the policy.
Fig.~\ref{fig:teaser} illustrates the concept. We define \emph{tactile primitives} as the short motions a robot performs while in contact. Rotating a peg to align it, tilting and wiggling the peg into the hole, and recovering from a tilt are all tactile primitives. During training, \method{} encodes the tactile primitives of past demonstrations and stores them in the \diff{tactile memory $\mathcal Z$}. At inference time, the VLA samples candidate action chunks from vision and language alone. We pair each candidate with the current contact state, which the force and tactile channels supply, and we query the \diff{memory} with that pair. \method{} returns the nearest stored primitive, and the distance to it scores the candidate. The robot executes the highest-scoring action. Touch therefore guides the action at inference time rather than through the policy weights. The tactile encoder has its own weights, yet they sit outside the VLA. The VLA therefore takes on a new modality and a new task without large-scale data collection or training.

Why does it work? Our hypothesis is that \method{} does not generate an action, but excavates the tail of the VLA policy's own action distribution. The fine contact motions of insertion \diff{may lie buried there}. Aligning, tilting, and recovering from a tilt look nearly alike in an image, so the policy has little cue to tell those primitives apart. A primitive that appears in only a few demonstrations \diff{may receive limited support during task adaptation}~\cite{florence2022ibc}. At inference time, the VLA samples $N$ candidate chunks, and the buried primitives can appear among them. \method{} reranks those candidates by contact rather than by likelihood, since force and touch may separate what vision cannot. \diff{A rarely sampled primitive} can therefore reach execution.
This is, in some manner, analogous to the neuroscience of the biological body, where motor primitives emerge through a series of probabilistic fluctuations induced by environmental interactions~\cite{petersson2003spontaneous, kargo2000rapid, gallace2009cognitive}.

We evaluate \method{} on five peg shapes with 32 insertion trials each. The baseline is the same VLA run without a verifier, fine-tuned on the same demonstrations. On the square and the round peg, which the demonstrations cover, \method{} raises success from 65.6\% to 84.4\% and from 84.4\% to 100.0\%. On the triangle, the pentagon, and the star, three shapes the memory never stored, it adds 28.1, 28.2, and 56.2 points. Misaligned trials drop from 25 to 2 across the five shapes. With a weaker fine-tuned policy, \method{} lifts success from 31.2\% to 75.0\%. A memory without primitive composition recovers only 3.2 of those 43.8 points.

The contribution of this paper is \method{}, a test-time verifier that adapts a pretrained VLA to object insertion with force and tactile modalities, from a limited number of demonstrations. \method{} keeps force and touch out of the policy input and pairs with any VLA that samples multiple candidates. Failure mode analysis suggests that what the memory holds matters as much as the framework itself, since diverse primitives, recovery motions included, drive the gain. We believe \method{} expands what a pretrained VLA can do beyond the capabilities its pretraining supplied, object insertion first among them.

\begin{figure*}[t]
\centering
\includegraphics[width=\textwidth]{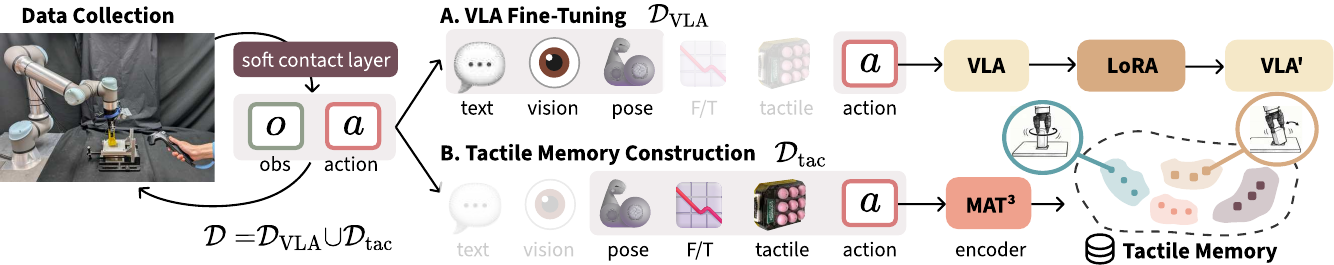}
\caption{\textbf{Training Stage.} We collect demonstrations through a soft
contact layer, which prevents the protective stops that excessive contact force
would trigger. The same demonstrations then serve two purposes. (A) They
fine-tune the VLA, which reads vision and language. (B) They build \method{}, which reads force/torque and tactile. Each branch
consumes a different subset of the recorded modalities.}
\label{fig:training}
\end{figure*}

\begin{figure*}[t]
\centering
\includegraphics[width=\textwidth]{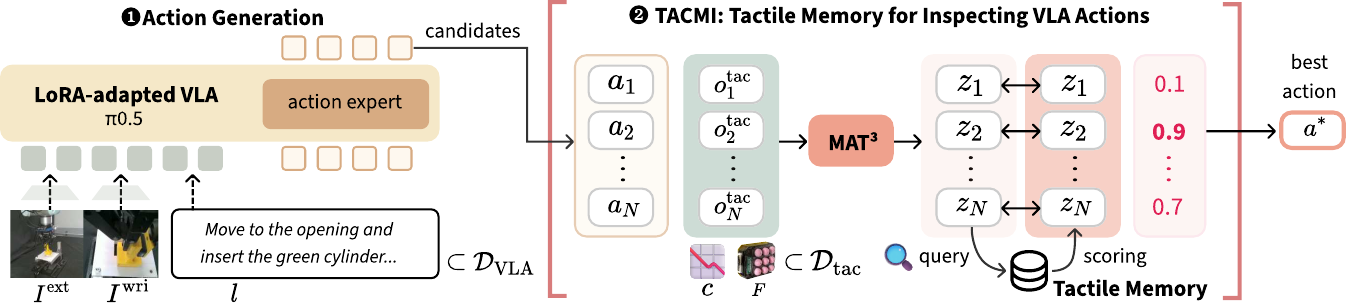}
\caption{\textbf{Inference Stage.} The VLA samples $N$ candidate action chunks
from vision and language alone. We pair every candidate with the current
force/torque and tactile reading, and each pair becomes one query into \method{}. \method{}
returns the nearest stored primitive for every query, and the distance to that
primitive scores the candidate. The robot executes the highest-scoring action,
so touch decides which candidate runs without ever entering the policy.}
\label{fig:inference}
\end{figure*}

\section{RELATED WORK}

\subsection{VLA Adaptation for Contact-Rich Manipulation}
\label{sec:rw-vla}

\diff{Vision-language-action (VLA) models inherit the language understanding and the visual priors of a vision-language model (VLM)~\cite{black2024pi0,black2025pi05,kim2024openvla}. Contact-rich manipulation has benefited little from that inheritance, since force and tactile feedback decide an insertion rather than semantics. Adapting a VLA to such a task therefore raises one design question: where the tactile signal enters. Recent work feeds tactile observations to the policy input of a multimodal robot policy~\cite{huang2025tactilevla,cheng2025omnivtla,zhang2026tacvla,zhang2025vtla}, while ForceVLA fuses force after the vision-language backbone, during action decoding~\cite{yu2025forcevla}. TAP-VLA renders tactile shear fields as visual annotations, which conditions the policy on touch without tactile pretraining~\cite{vandermerwe2026tapvla}. These approaches supply contact information through the observations or the internal representations of the policy. \method{} instead uses contact information to select among generated action candidates. The task-adapted VLA keeps its visual, linguistic, and proprioceptive input interface, and a separately learned tactile representation supports memory-based scoring.}

\subsection{Non-Parametric Memory for Robot Learning}
\label{sec:rw-memory}

Retrieving prior demonstrations is a practical route to data-efficient policy learning. Existing methods query an unlabeled dataset for relevant transitions or reusable sub-trajectories to augment training~\cite{du2023behaviorretrieval,nasiriany2022sailor}, or retrieve nearest-neighbor actions and video clips at execution time~\cite{pari2022vinn,papagiannis2025rx}. Recent extensions store the force and tactile signals that visual memories lack~\cite{yu2024mimictouch,kamijo2026tameso}. \diff{These methods feed the retrieved experience to action generation, either during training or at execution. \method{} inherits the tactile encoder \matthree{} and the memory construction of \tameso{}~\cite{kamijo2026tameso}, and changes what the memory is used for: the memory serves as a \textbf{verifier}, where a nearest-neighbor distance scores the candidate actions a VLA proposes and the memory itself never emits an action. The VLA generates every executable candidate, and the memory evaluates them.} Our working hypothesis is that the feasible action space narrows sharply during contact, so even a small demonstration set covers that space densely enough for reliable scoring.

\subsection{Inference-Time Policy Steering}
\label{sec:rw-verify}

\diff{Inference-time policy steering changes what a frozen policy executes, without touching the weights. Two families carry that idea. A verifier scores already generated candidates and selects among them, which improves foundation-model decisions~\cite{cobbe2021verifiers,lightman2024verify,snell2025scaling} and, for VLAs, ranks sampled actions by vision-language agreement, spatial grounding, or a learned robot reward model~\cite{kwok2025robomonkey,zhao2026verispace,kwok2026cover,dai2026rover}. A guidance method instead steers the sampling process itself, and TouchGuide learns a contact-feasibility model through contrastive learning, then pushes diffusion and flow-matching policies, $\pi_{0.5}$ among them, with the gradients of that model~\cite{zhang2026touchguide}. ViTaL combines visual verification and tactile-guided action refinement with a learned visuo-tactile world model~\cite{wu2026vital}, while verifier-free sampling selects among candidates from the agreement of the policy with itself~\cite{jang2026verifierfree}. Most of these criteria live in semantic space, where a jammed peg can look much like a correctly aligned one. \method{} investigates demonstration retrieval as the scoring mechanism instead, and learns a tactile encoder through masked prediction~\cite{kamijo2026tameso} so that a fixed nearest-neighbor rule scores each candidate pose target against the stored demonstration embeddings. The verifier of \method{} operates on already generated candidates, and leaves the internal sampling steps of the policy untouched while predicting no future observation. We evaluate this formulation as an addition to a fixed, task-adapted VLA for object insertion.}

\section{PRELIMINARIES}
\label{sec:preliminaries}

\subsection{Task, observations and actions}
\label{sec:task}

We consider contact-rich object insertion under a language instruction $\ell$.
At decision cycle~$t$, the system receives an observation
$o_t = (I_t^{\mathrm{ext}},\, I_t^{\mathrm{wri}},\,
x_t,\, g_t,\, \ell,\, c_t\, F_t)$,
where $I_t^{\mathrm{ext}}$ and $I_t^{\mathrm{wri}}$ are
RGB images from the external and wrist cameras,
$x_t \in \mathrm{SE}(3)$ is the end-effector pose,
$g_t \in \mathbb{R}$ is the gripper state, and
$c_t \in \mathbb{R}^{27}$ is a $3\!\times\!3$ array of
three-axis tactile forces, and
$F_t \in \mathbb{R}^{6}$ is the wrist force/torque (F/T).
This observation splits into two streams:
the policy observation
$o_t^{\mathrm{VLA}} = (I_t^{\mathrm{ext}},\,
I_t^{\mathrm{wri}},\, x_t,\, g_t,\, \ell)$
and the tactile observation
$o_t^{\mathrm{tac}} = (c_t,\, F_t,\, x_t)$.
We record every demonstration with all channels at once.
Writing $a_t$ for the action command, the resulting dataset
is $\mathcal{D} = \{(o_t,\, a_t)\}$, which splits into
$\mathcal{D}^{\mathrm{VLA}} = \{(o_t^{\mathrm{VLA}},\, a_t)\}$
and
$\mathcal{D}^{\mathrm{tac}} = \{(o_t^{\mathrm{tac}},\, a_t)\}$.

\subsection{Task adaptation of the VLA}
\label{sec:pi05}
We use $\pi_{0.5}$~\cite{black2025pi05} as the action generator $\pi$.
Given $o_t^{\mathrm{VLA}}$, the policy proposes an action
chunk $A_t = (a_{t,0},\, \dots,\, a_{t,H-1})
\in \mathbb{R}^{H \times 7}$, where $H$ is the prediction
horizon and each element specifies an absolute pose target
and gripper command.
The system executes $h_{\mathrm{exec}} \leq H$ actions
before requesting another chunk.
We adapt the $\pi_{0.5}$ policy with Low-Rank Adaptation (LoRA)~\cite{hu2022lora}. For an adapted weight matrix,

\begin{equation}
W_{\mathrm{adapt}}=W_0+B_{\mathrm{L}}A_{\mathrm{L}}\,,
\end{equation}
where $W_0$ is the frozen pretrained matrix, and $B_{\mathrm{L}}A_{\mathrm{L}}$ is a learned low-rank update. We train the adapters on task demonstrations $\mathcal D_{\mathrm{VLA}}$. At evaluation, we freeze the adapted policy $\hat{\pi_{0.5}},$ including its adapters.

\subsection{Encoding force-tactile representation}
\label{sec:tameso}
To encode the distributed tactile input $c_t$ and the
accompanying force/torque $F_t$ into a fixed-length
embedding, we adopt \matthree{}, a Transformer-based
encoder trained with masked-token prediction on
observation-action windows~\cite{kamijo2026tameso}.
Spatial tactile tokens and an action token let the encoder
relate contact patterns to motion.
Auxiliary force/torque and arm-pose inputs provide
physical context.
Temporal positional encoding identifies positions within
the window, rather than a measured task-phase signal.

Following prior work~\cite{kamijo2026tameso}, the \matthree{} encoder $f(\cdot)$ takes the 15 most recent
window of recent tactile observations $o^{\mathrm{tac}}_t$
paired with the executed actions, and produces a
256-dimensional embedding $z_t$ via global-average pooling
over time and tokens,
\begin{equation}
  z_t = f(o_{t-14:t}^{\mathrm{tac}},\; a_{t-14:t})\,.
\end{equation}
\diff{All episodes from $\mathcal{D}^{\mathrm{tac}}$ are encoded
in this form and stored as the tactile memory
$\mathcal{Z} = \{z_j\}_{j=1}^{M}$.}

\section{\MakeUppercase{\tmfull{} as Verifier}}
\label{sec:method}

\subsection{Overview}
\label{sec:overview}

\method{} adds contact feedback to candidate selection. 
Fig.~\ref{fig:training} illustrates the \textbf{training stage}, which
adapts the VLA, learns the tactile representation, and
builds memory from one set of demonstrations.
Fig.~\ref{fig:inference} illustrates the \textbf{inference stage}, which
ranks proposals using these fixed components.
The VLA proposes action chunks from images, robot state
and language.
\method~combines each candidate's first target with a shared
physical observation and history, and selects the chunk
whose query embedding lies closest to stored tactile
experience.
A target guard and Cartesian compliance controller then
convert the selected target into robot motion.

\subsection{Constructing tactile memory}
\label{sec:memory}

\diff{We build the tactile memory $\mathcal Z$ of \method{} from the
demonstration set $\mathcal D_{\mathrm{tac}}$ consisting of \emph{tactile
primitives}, the short contact motions an operator performs while seating a peg.
Section~\ref{sec:primitives} catalogues the primitives we collect.}
Construction slides a window over each demonstration,
normalizes the inputs, encodes each window with the
MAT$^{3}$ encoder, and pools the result into a
256-dimensional embedding.
\diff{This produces the tactile memory
$\mathcal{Z} = \{z_j\}_{j=1}^{M}$, where $M$ is the
number of stored segments.
The memory and query paths share the same encoder but
differ in one input. Memory embeddings take the action
token masked, whereas online query embeddings
expose the candidate action proposed by the VLA.}

\subsection{Generating and aligning candidates}
\label{sec:embed}
At cycle $t$, the policy generates $N$ candidate chunks,
\begin{equation}
  A_t^{(i)} \sim \pi_\phi(\,\cdot \mid
  o_t^{\mathrm{VLA}},\, \ell_i), \quad i = 1,\dots,N.
\end{equation}
The parameters $\phi$ include the trained LoRA adapters.
Each paraphrase $\ell_i$ varies the wording of the task
instruction while the visual and robot-state inputs remain
fixed.

For scoring, the verifier uses only the pose component of
the first action $a_{t,0}^{(i)} \in \mathbb{R}^{7}$,
discarding the gripper command.
This 6-dimensional pose target is combined with the
current tactile observation $o_t^{\mathrm{tac}}$ and
the recent history to form the query embedding.

\subsection{Encoding and selecting candidates}
\label{sec:score}
All candidates share the same physical context for
comparable scoring.
The encoder receives a window of the 15 most recent
tactile observations $o^{\mathrm{tac}}$ from a shared
history buffer, combined with the pose component of
candidate $i$'s first action $a_{t,0}^{(i)}$.
\diff{Unlike tactile memory construction, the action token is
not masked.}
The query embedding for candidate $i$ is
\begin{equation}
  q_t^{(i)} = f(o_{t-14:t}^{\mathrm{tac}},
  \; a_{t,0}^{(i)}).
\end{equation}
This embedding represents the combination of the current
contact state with a proposed action; it does not predict
the contact state that executing the proposal will produce.

We rank candidates by nearest-neighbor Euclidean distance
in embedding space.
The selected chunk is
\begin{align}
  d_t^{(i)} &= \min_{j=1,\dots,M}
    \| q_t^{(i)} - z_j \|_2, \\
  i^{\star} &= \argmin_{i=1,\dots,N} \;
    d_t^{(i)}, \\
  A_t^{\star} &= A_t^{(i^{\star})}.
\end{align}
\diff{For online retrieval speed we use
Voyager~\cite{spotifyvoyager} as the index implementation
of the tactile memory $\mathcal{Z}$.}
Approximate search may not return the
exact minimum.
Distance measures proximity in the learned representation,
not a calibrated probability of success.
For each candidate the scorer restores a shared history
snapshot before appending the candidate's action.
Only the winning action enters the persistent history.

\subsection{Execution interface and scope}
\label{sec:asymmetry}
The system executes only the first target of the selected
chunk $A_t^{\star}$ before replanning.
A force-aware contact-freeze guard adjusts the target.
Command conversion computes relative position and rotation
from the current state, applies translation scaling and
motion limits, and sends the bounded increments to a
Cartesian compliance controller.
TACMI runs at every decision cycle; no separate
force-threshold gate activates or deactivates the verifier.

A natural alternative is to bypass the VLA and directly
replay the action nearest to the current tactile state,
as prior retrieval-based controllers
do~\cite{kamijo2026tameso}.
Such a replay policy is bounded by the stored demonstration
set $\mathcal{A}_{\mathrm{tac}}$:
\begin{equation}
  \mathrm{supp}(\pi_{\mathrm{replay}})
  \subseteq \mathcal{A}_{\mathrm{tac}}\,,
\end{equation}
where support denotes the set of actions a policy can
produce.
TACMI selects among VLA proposals that may differ from any
stored action, so the stored experience guides a broader
range of motions than direct replay.
However, the selector cannot inject a corrective action
absent from the candidate set; success depends on both
the VLA's candidate coverage and the quality of the
distance ranking.

\section{EXPERIMENTS}
\label{sec:experiments}

\diff{Every experiment runs on a real robot with 32 insertion trials per
condition, and answers one of the following four questions:}

\begin{description}[leftmargin=!,labelwidth=\widthof{\Q{1}\,},labelsep=0.35em,itemsep=1.5pt,topsep=2pt,parsep=0pt,font=\bfseries]
\item[\Q{1}] Does reranking VLA action candidates with \method{} raise peg-in-hole success over the fine-tuned VLA alone?
\item[\Q{2}] Does a \method{} built on square and round pegs generalize to unseen peg geometries?
\item[\Q{3}] How much do recovery primitives in the \method{} contribute beyond insertion-only demonstrations?
\item[\Q{4}] Does a \method{} pair with any fine-tuned VLA, including one that shares none of its demonstrations?
\end{description}

\subsection{Experimental setup}
\label{sec:setup}

\paragraph{Hardware and Control}

\begin{figure}[t]
\centering
\includegraphics[width=\columnwidth]{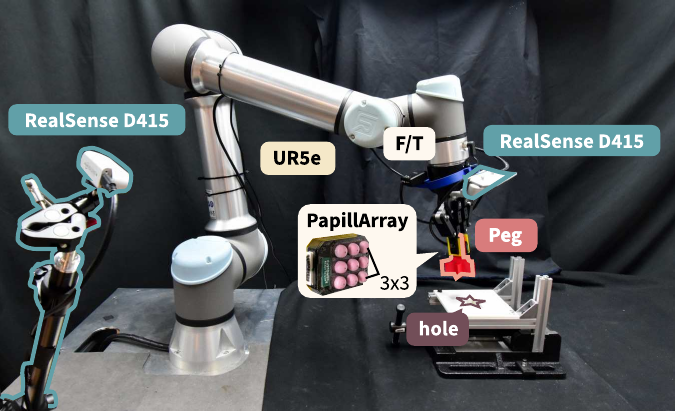}
\caption{\textbf{Real-robot setup.} A UR5e with an integrated wrist
force/torque sensor carries a Hand-e parallel gripper. One finger mounts a
PapillArray tactile sensor, which records distributed three-axis force at the
contact surface. The wrist stays rigid and carries no passive compliant
element.}
\label{fig:setup}
\end{figure}

As shown in Fig.~\ref{fig:setup}, we use a robotic arm (UR5e, Universal Robots A/S, Denmark) with an integrated F/T (force/torque) sensor and a parallel gripper (Hand-e, Robotiq, Canada). One finger of the gripper carries an optical-based tactile sensor (PapillArray, Contactile Pty Ltd, Australia), which records distributed three-axis force at the contact surface. We chose this sensor for its durability, since a peg-in-hole campaign loads the fingertip over hundreds of contact events. Two RGB cameras (RealSense D415, Intel Corporation, USA) supply the visual input of the policy, one riding on the wrist and one fixed beside the workspace, and both record at 10\,fps.

A workstation with a GPU (GeForce RTX 4090, NVIDIA Corporation, USA) runs the policy and the verifier, and the robot client queries that workstation at 15\,Hz. The inner compliance controller runs at 500\,Hz underneath that cycle. The wrist stays rigid and carries \emph{no} passive compliant element, so we absorb contact force in software instead. 
A soft contact layer limits commanded translation ahead of the Cartesian compliance controller. The layer activates on robot-base axis $i$ when $|F_i| > 10$\,N and releases when $|F_i| < 5.83$\,N. Let $u_i$ denote the desired displacement from the measured position, positive into contact. While active, the layer commands $u_i^{\mathrm{cmd}} = \min(u_i, \epsilon_i)$ with $\epsilon_i = 2$\,mm, and commands $0$ once $|F_i|$ exceeds the corresponding entry of $(22, 22, 35)$\,N. Otherwise the target passes unchanged. The layer leaves retraction free, and rotation and gripper commands pass unchanged.

\paragraph{Tasks and Pegs}
\label{sec:tasks}

\begin{figure}[t]
\centering
\includegraphics[width=\columnwidth]{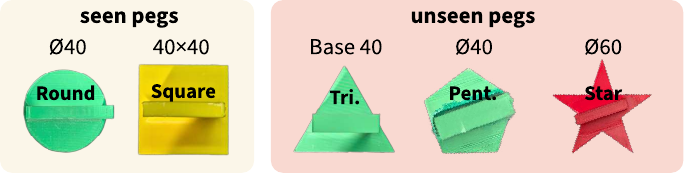}
\caption{\textbf{3D-Printed Pegs.} We 3D-print every peg together with its
matching hole at a 2\,mm insertion tolerance. The demonstrations cover the
round and the square peg. The triangle, the pentagon, and the star appear only
at test time.}
\label{fig:pegs}
\end{figure}

We evaluate peg-in-hole insertion with a pre-grasped peg, counting full seating
as success. Each peg and matching hole is 3D-printed with a 2\,mm insertion
tolerance following prior work~\cite{kamijo2026tameso}. Demonstrations cover
square and round pegs, while testing also includes unseen triangle, pentagon,
and star pegs (Fig.~\ref{fig:pegs}). Each shape and condition has 32 trials:
eight task instructions evaluated from four approach directions. We apply no
additional lateral offset and execute one action target before replanning.

\paragraph{Data Collection}
\label{sec:data}

\begin{figure}[t]
\centering
\includegraphics[width=\columnwidth]{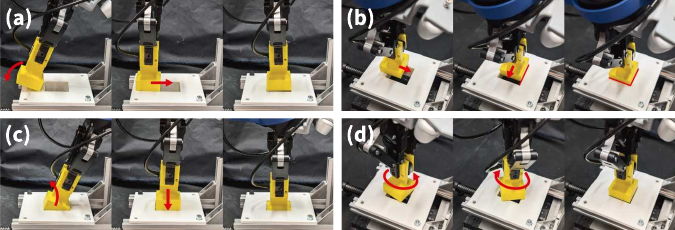}
\caption{\textbf{Collected Tactile Primitives.} Each panel shows one primitive
as three frames, and the red arrow marks the motion. 
(a) When the tilted peg touches down, it aligns on to the plate, and then slides toward the hole. (b) The peg touches the edge of the hole, and then is guided along it to align with the hole. (c) During insertion, the tilted peg rights itself, and then presses in. (d) The peg rotates about its vertical axis to align with the hole. Primitives (b) and (d) align the peg.
}
\label{fig:primitives}
\end{figure}

We collect demonstrations by teleoperating the arm with a VR controller (VIVE
Controller, HTC Corporation, Taiwan), and we record and control at 50\,Hz. The
robot grasps each peg in a vertical orientation. Every demonstration starts from
one of the four initial poses, and it ends once the
peg reaches full insertion. A single demonstration runs 150 to 300 time steps,
or 3 to 6 seconds. The resulting set $\mathcal D^{+}$ holds 64 successful demonstrations, 32 with the
square peg and 32 with the round peg, and those demonstrations cover the recovery and alignment
primitive actions shown in Fig.~\ref{fig:primitives}. A separate session recorded a second set
\diff{$\mathcal D^{-}$} on the same task, and its demonstrations insert the peg
without the primitive actions.

\paragraph{Training details}
\label{sec:training}
\diff{\textbf{$\pi_{0.5}$:}} We train the LoRA adapters for $\pi_{0.5}$ for
10\,000 steps on a single A100 40\,GB GPU (approximately
4 hours).
\diff{The adapters take rank 16 on the PaliGemma backbone and rank 32 on the
action expert.}

\diff{\textbf{\matthree{}:}} The \matthree{} encoder trains until convergence on
a single RTX 4080 GPU in approximately 2 hours. \diff{Prior
work~\cite{kamijo2026tameso} assumes a soft wrist and reads a separately
measured gripper pose, while our platform keeps the wrist rigid and supplies arm
pose alone, so we train a version modified for that interface.}

\paragraph{Tactile memory with different primitives}
\label{sec:primitives}
\diff{Fig.~\ref{fig:primitives} shows the tactile primitives the demonstrations
cover.} (a)~A tilted peg touches down, aligns on the plate surface,
and slides toward the hole.
(b)~The peg touches the edge of the hole and is guided
along it to align.
(c)~During insertion the tilted peg rights itself and
presses in.
(d)~The peg rotates about its vertical axis to align with
the hole.
Primitives (b) and (d) address misalignment failures, and
primitive (c) addresses tilting failures.
Vision separates these motions poorly, since the peg
appears near the hole in every case.
\diff{We build two memories from these recordings.
$\mathcal D^{-}_{\mathrm{tac}}$ holds the insertion primitive of panel (a)
alone, and $\mathcal D^{+}_{\mathrm{tac}}$ adds the recovery primitives of
panels (b) to (d) to that same primitive.}

\paragraph{Compared conditions}
\label{sec:baselines}
\diff{The two demonstration sets $\mathcal D^{+}$ and $\mathcal D^{-}$ yield two
policies and two memories, and we evaluate every pairing. We adapt $\pi_{0.5}$~\cite{black2025pi05} with
LoRA~\cite{hu2022lora} on $\mathcal D^{+}_{\mathrm{VLA}}$ and on
$\mathcal D^{-}_{\mathrm{VLA}}$, where each demonstration carries several
instructions for the same task. Every condition shares the execution controller
and the trial sequence, so the policy and the selector vary independently:}
\begin{itemize}[leftmargin=*,itemsep=1.5pt,topsep=2pt,parsep=0pt]
\item \diff{\textbf{\loraplus{}}: the policy adapted on
$\mathcal D^{+}_{\mathrm{VLA}}$, run without a verifier. The policy draws one
instruction at random from the eight paraphrases and executes the single action
chunk sampled from that instruction.}
\item \diff{\textbf{\loraminus{}}: the policy adapted on
$\mathcal D^{-}_{\mathrm{VLA}}$, run the same way without a verifier. A separate
session collected $\mathcal D^{-}_{\mathrm{VLA}}$ with the soft contact layer
enabled, so training uses the commanded targets rather than the operator
targets.}
\item \diff{\textbf{\methodplus{}}: reranking over the memory built from
$\mathcal D^{+}_{\mathrm{tac}}$, which stores the recovery primitives beside the
insertion primitives. This selector samples $N = 8$ candidate chunks, one for
each of the eight instruction paraphrases, and reranks them.}
\item \diff{\textbf{\methodminus{}}: the same pipeline over the reduced memory
$\mathcal D^{-}_{\mathrm{tac}}$, which holds insertion primitives alone. That
composition follows prior work~\cite{kamijo2026tameso}, the closest
retrieval-based approach using array-based tactile sensors.}
\end{itemize}
\diff{The gap to the policy alone measures what verification is worth, and
the gap between the two memories what the recovery primitives add.}

\emph{Why not other baselines?--}
Existing tactile verifiers train a dedicated scorer on
positive-negative pairs or learn a visuo-tactile world
model~\cite{zhang2026touchguide,wu2026vital}. Both assume an optical sensor on a
rigid fingertip, while our platform carries distributed
force taxels, so a port would test our adaptation rather
than their method.
Vision-language verifiers~\cite{kwok2025robomonkey,zhao2026verispace,kwok2026cover} rank
candidates by semantic agreement with the instruction, but
a jammed peg looks much like an aligned one in an image, so
semantics cannot separate the candidates that matter here.

\paragraph{Failure taxonomy}
\label{sec:failure-taxonomy}
We set a taxonomy of failure modes in insertion and label the failure mode at every trial. 
\begin{itemize}[leftmargin=*,itemsep=1.5pt,topsep=2pt,parsep=0pt]
\item \textbf{Success}: the peg enters the hole and seats fully.
\item \textbf{Misalignment}: the peg does not align with the hole. More than approx. 20\% of the bottom of the peg remains outside the hole.
\item \textbf{Tilting}: a large orientation error makes the peg meet the rim on
one side, including jamming in the hole.
\item \textbf{Abort}: the run ends due to a software F/T limit, a protective stop, or a critical error such as the pegs physically broken.
\end{itemize}
The operator first answers two binary questions, whether the arm
reached the hole and whether the peg entered it, and then assigns one or more
outcome labels. We allow multiple labels per trial, since a misaligned peg
often tilts as well.

\subsection{Does \method{} Reranking Improve Insertion Success? (\Q{1})}
\label{sec:q1}

We compare the fine-tuned VLA against the same policy with \methodplus{}
reranking on every peg shape. Both conditions share the policy checkpoint, the
controller, and the trial sequence, so the gap between them measures what
reranking is worth. Table~\ref{tab:main} reports both conditions under
\loraplus{} on all five shapes, \diff{beside the failure modes behind every
rate.} Reranking raises success on every shape we ran, and lowers none.
\methodplus{} adds 15.6 points on the round peg and 18.8 points on the square
peg, the two shapes behind the demonstrations. Both start high, since the bare
policy already reaches 84.4 on the round peg. The gain widens on the shapes the
memory never stored. \methodplus{} adds 28.1 points on the triangle, 28.2 points
on the pentagon, and 56.2 points on the star, which
Section~\ref{sec:q2} reads in detail. \diff{Every run reached the hole, so every
failure happened at the rim or below it, and misalignment is the mode that
verification removes. \loraplus{} without a verifier leaves 25 misaligned trials
across the five shapes, and \methodplus{} leaves 2. A peg that slides across the
plate beside the hole produces a tactile reading that no stored primitive
matches.} Reranking therefore helps most where the policy alone is
weakest, which is where a verifier has the most room to work.

\begin{table}[t]
    \centering
    \footnotesize
    \setlength{\tabcolsep}{3pt}
    \caption{\textbf{Effectiveness of the verifier (\Q{1}, \Q{2}).} Insertion
             outcome over 32 trials per row. The demonstrations cover the round
             and the square peg alone, and the other three shapes appear only at
             test time.}
    \label{tab:main}
    \begin{tabular}{ll|ccc|c}
    \toprule
    \textbf{Peg} & \textbf{Verifier}
      & \textbf{Misalign} & \textbf{Tilting} & \textbf{Abort}
      & \textbf{Success\,[\%]} \\
    \midrule
    \multicolumn{6}{l}{\cellcolor{yellow!10}\loraplus{}} \\
    \midrule
    \peground\hspace{2pt}Round
      & w/o verifier
        & \fc{1} & \fc{4} & \fc{0} & 84.4 \\
    \pegtag{seen} & \methodplus{} (ours)
        & \fc{0} & \fc{0} & \fc{0} & \hcb{\textbf{100.0}} \\
    \cmidrule(l){1-6}
    \pegsquare\hspace{2pt}Square
      & w/o verifier
        & \fc{1} & \fc{11} & \fc{0} & 65.6 \\
    \pegtag{seen} & \methodplus{} (ours)
        & \fc{2} & \fc{5} & \fc{0} & \hcb{\textbf{84.4}} \\
    \cmidrule(l){1-6}
    \pegtriangle\hspace{2pt}Tri.
      & w/o verifier
        & \fc{10} & \fc{8} & \fc{0} & 59.4 \\
    \pegtag{unseen} & \methodplus{} (ours)
        & \fc{0} & \fc{3} & \fc{2} & \hcb{\textbf{87.5}} \\
    \cmidrule(l){1-6}
    \pegpentagon\hspace{2pt}Pent.
      & w/o verifier
        & \fc{3} & \fc{10} & \fc{3} & 65.6 \\
    \pegtag{unseen} & \methodplus{} (ours)
        & \fc{0} & \fc{1} & \fc{1} & \hcb{\textbf{93.8}} \\
    \cmidrule(l){1-6}
    \pegstar\hspace{2pt}Star
      & w/o verifier
        & \fc{10} & \fc{26} & \fc{10} & 18.8 \\
    \pegtag{unseen} & \methodplus{} (ours)
        & \fc{0} & \fc{7} & \fc{3} & \hcb{\textbf{75.0}} \\
    \bottomrule
    \end{tabular}
\end{table}

\begin{table}[t]
    \centering
    \footnotesize
    \setlength{\tabcolsep}{2pt}
    \caption{\textbf{Ablation study (\Q{3}, \Q{4}).} Rows name the scoring
             memory, headers the adaptation set of the policy. 
             \dsetminus{} contains separately collected insertion-only demonstrations.
             Gain is relative to
             the first row.}
    \label{tab:transfer}
    \begin{tabular}{ll|ccc|cc}
    \toprule
    \textbf{Peg} & \textbf{Verifier}
      & \textbf{Misalign} & \textbf{Tilt} & \textbf{Abort}
      & \textbf{Success\,[\%]} & \textbf{Gain\,[\%]} \\
    \midrule
    \multicolumn{7}{l}{\cellcolor{yellow!10}\loraplus{}} \\
    \midrule
    \peground\hspace{2pt}Round
      & w/o verifier
        & \fc{1} & \fc{4} & \fc{0} & 84.4 & -- \\
    \pegtag{seen} & \methodminus{}
        & \fc{0} & \fc{1} & \fc{1} & \hcs{96.9} & \hcs{+12.5} \\
      & \methodplus{}
        & \fc{0} & \fc{0} & \fc{0} & \hcb{\textbf{100.0}} & \hcb{\textbf{+15.6}} \\
    \cmidrule(l){1-7}
    \pegsquare\hspace{2pt}Square
      & w/o verifier
        & \fc{1} & \fc{11} & \fc{0} & 65.6 & -- \\
    \pegtag{seen} & \methodminus{}
        & \fc{1} & \fc{8} & \fc{2} & \hcs{71.9} & \hcs{+6.3} \\
      & \methodplus{}
        & \fc{2} & \fc{5} & \fc{0} & \hcb{\textbf{84.4}} & \hcb{\textbf{+18.8}} \\
    \midrule
    \multicolumn{7}{l}{\cellcolor{yellow!10}\loraminus{}} \\
    \midrule
    \pegsquare\hspace{2pt}Square
      & w/o verifier
        & \fc{10} & \fc{22} & \fc{4} & 31.2 & -- \\
    \pegtag{seen} & \methodminus{}
        & \fc{7} & \fc{21} & \fc{11} & \hcs{34.4} & \hcs{+3.2} \\
      & \methodplus{}
        & \fc{0} & \fc{3} & \fc{8} & \hcb{\textbf{75.0}} & \hcb{\textbf{+43.8}} \\
    \bottomrule
    \end{tabular}
\end{table}

\subsection{Does \method{} Generalize to Unseen Pegs? (\Q{2})}
\label{sec:q2}

The demonstrations cover the square and the round peg alone. We run the same
\methodplus{} on the triangle, the pentagon, and the star, three shapes the
memory never stored, under the protocol of Section~\ref{sec:setup}.
Table~\ref{tab:main} reports all three shapes. \methodplus{} raises the triangle
from 59.4 to 87.5 and the pentagon from 65.6 to 93.8, gains of 28.1 and 28.2
points. Both exceed the 18.8 points \methodplus{} adds on the square peg, a
shape the demonstrations do cover. The star separates the two conditions
furthest. The bare policy reaches 18.8 there, and \methodplus{} raises it to
75.0. That gain of 56.2 points is the largest we measured, and the memory had
stored neither the shape nor its contact pattern. \diff{The failure modes behind
the star locate that gain: misalignment falls from 10 to 0 and tilting from 26
to 7.} The memory itself stays fixed across all three shapes, so the primitives
it holds for the square and the round peg already score contact states that a
new geometry produces.

\suppressfloats[t]
\begin{figure}[t]
\centering
\includegraphics[width=\columnwidth,trim=0 8pt 0 0,clip]{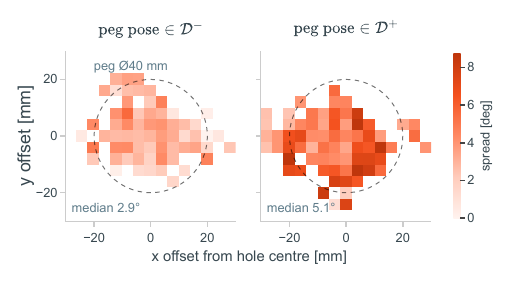}
\caption{\textbf{What the memory commands around the hole.} Each cell reports
the median orientation spread commanded in a 4\,mm cube at that position, taken
over the cubes stacked in that column. The left panel holds the insertion-only
set $\mathcal D^{-}$ and the right panel the set \diff{$\mathcal D^{+}$} of \methodplus{},
which adds the recovery primitives. Both memories contribute the same number of
frames and the same number of samples per cube, so neither map gains from being
visited more often. The dotted circle marks one peg radius, so most of the
mapped area lies outside the peg itself. \methodplus{} commands a wider range of peg
orientations than $\mathcal D^{-}$ does at the same positions.}
\label{fig:wiggle}
\end{figure}

\subsection{Do Recovery Primitives Matter? (\Q{3})}
\label{sec:q3}

We hold the pipeline fixed and change only what the memory stores.
\methodplus{} stores insertion and recovery primitives, \diff{while the reduced
memory $\mathcal D^{-}_{\mathrm{tac}}$ of \methodminus{} stores insertion
primitives alone. The gap between those two rows therefore compares the two
memory configurations.} Table~\ref{tab:transfer} separates the two
memories. \diff{On the square peg, \methodminus{} adds 6.3 points to \loraplus{}
and \methodplus{} adds 18.8. The memory holding recovery primitives therefore
reaches 12.5 percentage points higher success than the insertion-only memory.
The round peg leaves far less room, since the bare policy already
reaches 84.4 there. \methodminus{} adds 12.5 points and \methodplus{} adds 15.6,
which separates the two memories by 3.1 points.} A shape the policy already
handles cannot show what recovery is worth. \diff{\methodplus{} cuts tilting from 26 to 7 on the star and from
22 to 3 on \loraminus{}, yet never drives the count to zero. That reduction is
consistent with the richer recovery experience stored in the memory, which
Fig.~\ref{fig:wiggle} maps.} The map bins
every commanded peg position around the hole into 4\,mm cubes and scores each
cube by the mean geodesic spread of the orientations commanded inside it. The
memory of \methodplus{} reaches a median spread of $5.1^\circ$ per cube against
$2.9^\circ$ for the insertion-only \diff{$\mathcal D^{-}_{\mathrm{tac}}$} at the
same positions, a ratio of 1.8 with a 95\% bootstrap interval of $[1.5, 2.1]$.
That extra range of orientations is what a candidate needs to reseat a peg that
met the rim.

\subsection{Does \method{} Work with a VLA Sharing No Demonstrations? (\Q{4})}
\label{sec:q4}

We pair one \methodplus{} with a second fine-tuned VLA whose demonstrations the
memory does not share. The cross table of policy against verifier separates what
the memory contributes from what the policy already provides. \diff{Without a
verifier, \loraminus{} reaches 31.2\% success on the square peg, against 65.6\%
for \loraplus{}.} \methodplus{} improves success by 18.8 percentage points for
\loraplus{} and 43.8 points for \loraminus{} (Table~\ref{tab:transfer}), \diff{so
the larger gain lands on the weaker policy.} \diff{The weaker policy also separates
the two memories furthest, since \methodminus{} adds 3.2 points there while
\methodplus{} adds 43.8.} A policy that fails often drives the peg into contact
states that no insertion primitive resembles, and the nearest neighbor of such a
state carries no useful score. Recovery primitives populate exactly that region
of the memory, which is why the primitives matter most where the policy is
weakest. \diff{The failure modes price a memory without them. \methodminus{}
lowers misalignment on \loraminus{} from 10 to 7, leaves tilting at 21, and
raises abort from 4 to 11, which holds success at 34.4.
\methodplus{} also raises abort, from 0 to 2 on the triangle and from 4 to 8 on
\loraminus{}, which we read as a change in how a failure ends rather than as a
new failure.}

\section{CONCLUSION}

This paper presents \method, a test-time verification framework that adapts a pretrained
VLA to contact-rich manipulation by tactile memory retrieval. \method~holds the missing modality outside
the policy and reranks the candidates that the VLA samples from vision and
language alone. The policy never reads touch, yet insertion success rises
substantially over the VLA alone without a verifier. The
\diff{observed gains vary with the composition of the stored primitives}, and the same memory also helps a second VLA
whose demonstrations it never shared. We expect verification by touch to serve
as a foundation for any task that force and contact decide.

\textbf{Limitations.}
\diff{
This study instantiates \method~with
one VLA family and one array-based tactile sensor.
Extending \method~to other VLA families
and to other tactile inputs, vision-based sensors such as GelSight
among them, is a valuable direction that this study leaves open.
We likewise evaluated one contact-rich task, yet
the memory stores short contact motions rather than a task policy,
so the stored primitives may score contact states that arise in
tasks the demonstrations never covered. Extending the tactile memory
with human demonstrations collected through devices such as UMI is a
further direction, since the memory grows without retraining the
policy.
}

\section*{ACKNOWLEDGMENT}

\diff{We used Claude and GPT in this work for prototyping code, for improving
the grammar and the wording of the manuscript, and for the small illustrations
in the graphical abstract. The authors take full responsibility for the
content.}

\FloatBarrier
\bibliographystyle{IEEEtran}
\bibliography{root}
\end{document}